# Using LLM-Generated Scale Responses in Structural Equation Modeling: A Tutorial From Generation to Psychometric Checks

Yoona Jang

Genesislab, Seoul, Republic of Korea

## Author Note

Correspondence concerning this article should be addressed to Yoona Jang, Genesislab, Seoul, Republic of Korea. Email: pollux_15@daum.net

The author is employed by Genesislab, the developer of the workflow tool Agentria used in this study. Token costs for the LLM calls were covered by the author's employer.

# Abstract

Large language models (LLMs) are increasingly used to generate survey responses to items that respondents did not answer, yet little guidance exists on what to check, and how far results can be interpreted, when such generated scale responses enter structural equation modeling (SEM). This tutorial presents a procedure for generating scale responses with an LLM and for checking the generated data and choosing an analysis level without observed responses. Using the 16-item academic engagement scale of the Korean Children and Youth Panel Survey 2018 ($N = 2,590$ seventh graders), this tutorial illustrates generating one item from the remaining items of the same scale (Example 1) and generating all 16 items from respondents' other answers in the same survey, assuming the scale had not been administered (Example 2). Observed engagement responses were used only to evaluate the checks. In Example 1, 96–97% of generated answers equaled the rounded mean of the other three items, and the generated item's standardized loading exceeded 1. In Example 2, generated and observed total scores correlated .69, but item-level confirmatory factor analysis showed inflated factor correlations, an improper solution under ordinal (WLSMV) estimation, and poor fit under continuous (MLR) estimation. In SEM with subscale mean scores as observed outcomes, path directions and significance matched the observed data under both estimators, although path coefficients and explained variance were somewhat larger. Whether generated scale responses are usable is thus a question of analysis level, and agreement rates and fit indices alone are poor guides to that level.

# Introduction

Social science research has long faced the cost of recruiting samples, missing data from item nonresponse and attrition, and variables that were not included in a survey design. Researchers have begun to use large language models (LLMs) to ease these constraints. When given personas describing demographic and background characteristics, LLMs have been reported to reproduce the opinion distributions of particular groups to a considerable degree (Argyle et al., 2023), and agents built from interviews with about 1,000 real individuals have reproduced those individuals' survey responses (Park et al., 2024). Other studies have used respondents' answers to some items to predict their responses to items that were never asked (Kim & Lee, 2024; Ku et al., 2026). This approach, which reproduces a specific person from that person's own data, is called a digital twin.

Several limitations have also been reported. Responses generated by LLMs often have means close to those of human data but smaller variances, and regression coefficients estimated from them frequently differ from those in human data (Bisbee et al., 2024). Homogenization, in which minority opinions disappear and responses collapse toward the most common answer, has also been reported (Li et al., 2025; Wang et al., 2025). Even digital twins built from more than 500 responses per person correlated only about .20 on average with the individuals' own responses (Peng et al., 2026). In addition, results can change with researchers' choices of persona construction, prompt wording, and model settings, a problem of analytic flexibility (Cummins, 2026).

What researchers who use SEM ultimately report is not the agreement of individual responses but parameters such as factor loadings, factor correlations, and path coefficients, together with the conclusions drawn from them. Recent studies have examined the reliability, factor structure, measurement invariance, and mediation effects of LLM responses (Lehtonen & Buder-Gröndahl, 2026; Lukauskas & Šarkauskaitė, 2026; Zhang & Ma, 2026). These studies examined the factor structure or measurement invariance of generated responses with factor-analytic and network methods, or estimated mediation effects with observed scores. In the literature reviewed for this tutorial, no study was found that examined how generated responses behave in structural equation models that include paths between latent variables. Moreover, the steps a researcher should follow when using generated scale responses in SEM research—what to check and in what order, whether to analyze at the item level or the score level, and how to interpret and report the results—have not been organized into a single procedure.

The purpose of this tutorial is to present a procedure for judging the level at which generated scale responses can be used in analyses when observed responses are not available. The tutorial first describes how responses were generated from a Korean youth panel data set and the criteria used to evaluate them. It then shows how closely the generated responses agree with each student's observed responses, and compares models estimated from the generated data with those estimated from the observed data at the item level (confirmatory factor analysis and latent-variable SEM) and at the score level (SEM with mean scores). Finally, on the basis of these results, a procedure for checking generated data without observed responses is presented. The illustration uses one data set and one model.

# Background

## Persona Prompting, Parameter-Based Simulation, and Digital Twins

The most common way to emulate respondents with an LLM is persona prompting. The researcher defines a character by demographics, such as "You are a seventh-grade boy," and asks questions. Because all respondents in the same condition receive the same prompt, the LLM tends to produce the typical answer for the group, and the variance of responses shrinks (Wang et al., 2025). A persona is not a real person, so there is no ground truth against which to compare its answers.

For psychometricians, "simulation" usually means Monte Carlo simulation. The researcher specifies parameters such as factor loadings, factor correlations, and sample size, generates artificial responses from those parameters, and evaluates estimation methods. The respondents do not exist, but the researcher knows the true values, which is the strength of this approach.

A digital twin starts from the data of one real respondent: not only demographics but the answers that person actually gave to other items. Two people with the same demographics become different twins if their actual responses differ. The researcher does not specify parameters, and accuracy can be checked against the items the person actually answered. In this tutorial, the criterion that separates the two approaches is whether the LLM receives only group attributes or the person's own responses (Table 1).

**Table 1**

*Comparison of Persona Prompting, Parameter-Based Simulation, and Digital Twins*

| Aspect | Persona prompting | Parameter-based simulation | Digital twin |
| --- | --- | --- | --- |
| Starting point | Demographics set by the researcher | Parameters set by the researcher | The respondent's own responses |
| Unit generated | A hypothetical typical person | A hypothetical respondent | One per real respondent |
| Generating rule | Knowledge learned by the LLM | Explicit statistical model | LLM knowledge + the person's actual responses |
| Validation | No ground truth | True values known to the researcher | The person's actual responses |
| Main risks | Stereotyping, variance shrinkage | Model misspecification | Variance shrinkage, distorted relations among factors, prompt sensitivity |

## Related Work

The person-level accuracy of twins varies widely across studies. Park et al. (2024) reported that agents built from two-hour in-depth interviews with about 1,000 people reproduced their General Social Survey (GSS) responses at 85% of the consistency with which the same people answered again two weeks later. In contrast, Peng et al. (2026) applied twins built from more than 500 responses per person to 19 preregistered studies (1,784 participants) and found an average correlation of about $r = .20$ with human responses. Kim and Lee (2024) reported that a model fine-tuned on GSS data predicted individual responses to questions never asked in the survey with an AUC of about .73.

Studies examining LLM responses psychometrically are also increasing (Table 2). Lukauskas and Šarkauskaitė (2026) reported that when LLMs answered scales including the UWES-17 under personas, the share of a general factor increased and the indirect effect in a mediation model was larger than in human data (.42 vs. .16). Lehtonen and Buder-Gröndahl (2026) gave LLMs part of each respondent's own responses (20%, 50%, or 80%) and had them fill in the rest; with 50% or more, the factor structure of the human data was retained in confirmatory factor analysis, but with only 20% most models did not converge. They also compared LLMs with a simple baseline that chose answers by semantic similarity between items, and the advantage of LLMs shrank as fewer responses were given. Zhang and Ma (2026) examined the measurement invariance of digital twins built from individual-level data with network methods, found only partial configural invariance, and reported that contextual cues such as time or social events hardly changed accuracy.

**Table 2**

*Recent Studies Related to This Tutorial*

| Study | Information given to the LLM | Main analyses | Relation to this tutorial |
| --- | --- | --- | --- |
| Lehtonen & Buder-Gröndahl (2026) | Part of the respondent's own responses (20%, 50%, 80%) | Agreement, covariance recovery, confirmatory factor analysis, semantic-similarity baseline | Predicting the rest from part of a person's responses (Example 1) |
| Lukauskas & Šarkauskaitė (2026) | Demographic profiles (personas) | Exploratory factor analysis, general-factor share, mediation with observed scores | Inflation of factor relations and paths |
| Zhang & Ma (2026) | Individual-level data (from demographics to full questionnaires) | Network-based measurement invariance, predictive validity | Twins given their own responses; effect of contextual cues |
| Peng et al. (2026) | More than 500 responses per person | Agreement on outcome variables across 19 studies | Need for a background-only comparison condition |
| Ku et al. (2026) | Responses to other items in the same survey | Accuracy on unanswered items, machine-learning baselines | Predicting a target variable from other items (Example 2) |

## Distortions Expected in Generated Responses

A response generated once per respondent at temperature 0 can be viewed as a single most plausible answer chosen from that respondent's other data. This tutorial considers it by analogy with regression imputation in missing-data analysis. Regression imputation fills in values predicted from other variables without an error term, and it is known to reduce the variability of the imputed variable and to overestimate correlations (Baraldi & Enders, 2010). Unlike regression imputation, which estimates the prediction model from cases in which the target variable is observed, the twins in Example 2 never saw a single response to the target scale. If generated responses nevertheless behave like regression imputation, the following distortions may appear.

- Variance shrinkage: responses cluster in the middle, and the extreme categories become rare.
- Exaggerated relations among variables: relations between generated scores and other variables may appear stronger than they are.

- Absence of item-specific error: because a respondent's answers to several items are generated from a single estimated state, there is little variation specific to each item. Measurement models assume that each item is the sum of a common factor and item-specific error, so loadings and factor correlations may approach 1, or solutions may become improper.

Such distortions may not be visible in the agreement of individual responses. Generated responses should therefore be evaluated not only by agreement rates but also by response distributions and by the parameters of measurement and structural models.

# Method

## Data

The example data come from the Korean Children and Youth Panel Survey 2018 (KCYPS 2018; National Youth Policy Institute [NYPI], 2018). KCYPS 2018 sampled fourth graders and seventh graders (first-year middle school students) nationwide in 2018 and follows them annually; the Wave 1 (2018) student and parent surveys of the seventh-grade cohort were used. Because the data set contains psychological scales with known factor structures together with rich responses on each student's time use, relationships, emotions, and media use, it is suitable for illustrating twins built from responses other than the target scale.

The target scale is the 16-item academic engagement scale used in KCYPS 2018, which is based on the Korean Academic Engagement Inventory (Lee & Lee, 2012). It has four subscales—dedication, vigor, efficacy, and absorption—with four items each. Responses are given on a 4-point scale (1 = *not at all true*, 2 = *somewhat untrue*, 3 = *somewhat true*, 4 = *very true*), and there are no reverse-worded items. The original academic engagement measure (Schaufeli et al., 2002) has three factors (vigor, dedication, and absorption); efficacy was added in the Korean inventory. All 2,590 students in Wave 1 answered all 16 items, so there were no missing data. Items are referred to by subscale name and number (Table 3).

**Table 3**

*The 16 Academic Engagement Items*

| Subscale | Item | Content |
| --- | --- | --- |
| Dedication | Dedication 1 | I clearly know the meaning and purpose of what I study. |
| Dedication | Dedication 2 | I think studying is worth taking on as a challenge. |
| Dedication | Dedication 3 | I feel proud when I study. |
| Dedication | Dedication 4 | I think I can realize myself through studying. |
| Vigor | Vigor 1 | When I study, I feel strong and lively. |
| Vigor | Vigor 2 | I feel energized when I study. |
| Vigor | Vigor 3 | I feel mentally strong when I study. |
| Vigor | Vigor 4 | When I get up in the morning, I want to go to school for classes. |
| Efficacy | Efficacy 1 | I am good at studying. |
| Efficacy | Efficacy 2 | I am second to none when it comes to studying. |
| Efficacy | Efficacy 3 | I am confident in studying. |
| Efficacy | Efficacy 4 | I am capable of solving even difficult tasks. |
| Absorption | Absorption 1 | When I study, I forget everything else around me. |
| Absorption | Absorption 2 | Once I start studying, I become completely absorbed. |
| Absorption | Absorption 3 | While studying, I sometimes find myself concentrating without noticing. |
| Absorption | Absorption 4 | Time passes quickly when I study. |

*Note.* The items were administered in Korean. The English wording was translated for this article and is not a validated English version.

The predictors in the structural model were the 14-item teacher relationship scale and the four autonomy support items of the parenting attitude scale from the same survey. Both were chosen on the basis of self-determination theory, which holds that self-motivation increases when the basic psychological needs for autonomy, competence, and relatedness are satisfied (Ryan & Deci, 2000); teacher involvement and autonomy support have been treated as social-contextual factors that predict students' engagement in learning (Skinner & Belmont, 1993). The association between teacher–student relationships and school engagement has been confirmed meta-analytically (Roorda et al., 2011), and a positive effect of the teacher relationship on academic engagement has been reported for the same KCYPS 2018 seventh-grade Wave 1 data (Jeong, 2021). Parental autonomy support is related to children's academic achievement and autonomous motivation (Vasquez et al., 2016), and a positive association with middle school students' academic engagement has also been reported (Cho, 2025). Both predictors are multi-item scales and can therefore be specified as latent variables (Figure 1).

**Figure 1**

*Structural Model in Example 2*

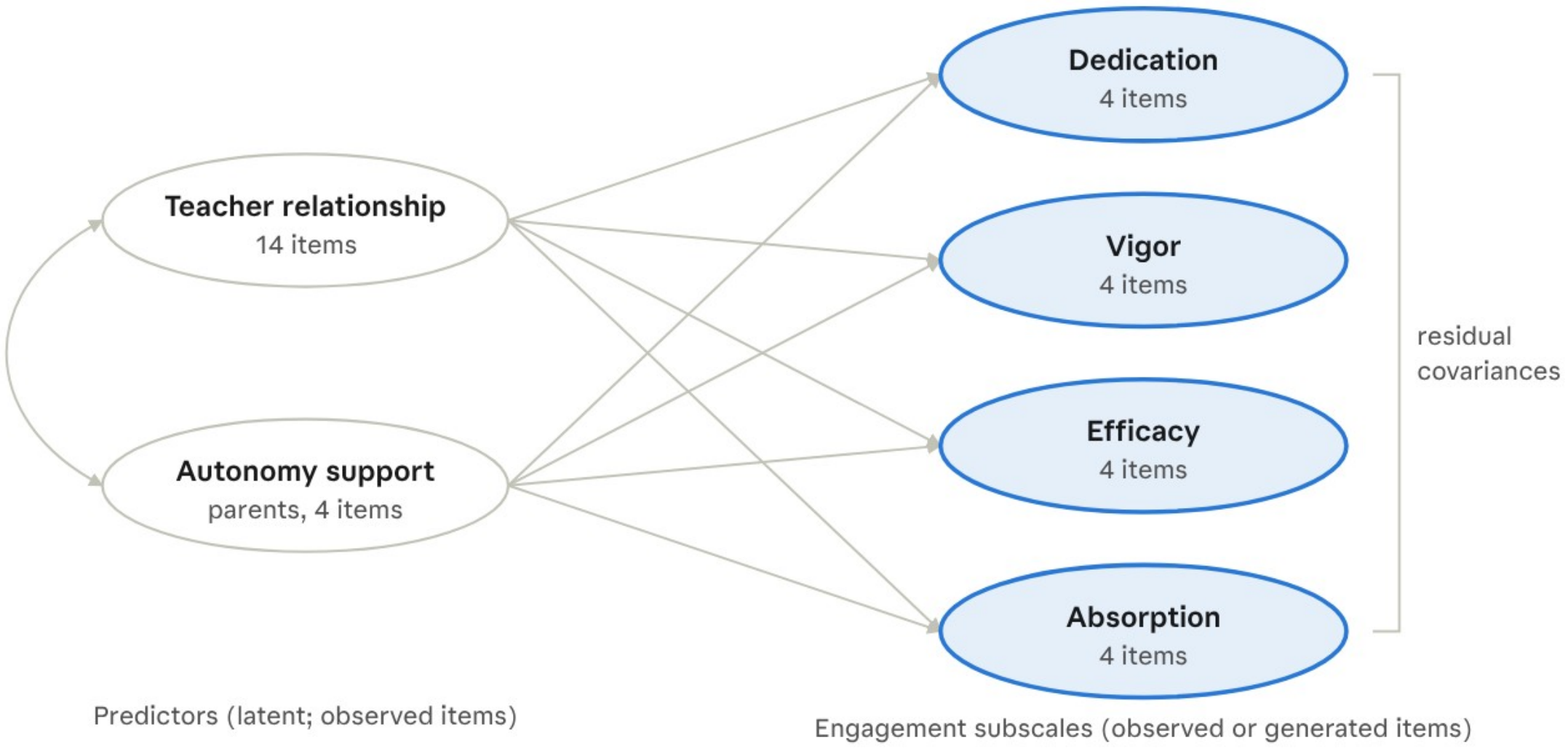

*Note.* Teacher relationship and parental autonomy support (latent variables) each predict the four academic engagement subscales, and the residuals of the subscales are allowed to covary. In the score-level analysis, academic engagement enters as subscale mean scores (observed variables) instead of latent variables.

## Generation Approach

In principle, responses can be generated with a chat-based LLM interface. However, when several respondents are processed within one conversation, earlier responses can influence later ones, and information about one respondent can leak into the responses of the next. Instructions also vary slightly from one request to the next, and no record remains of which information produced which response. The answer to analytic flexibility is not to eliminate choices but to fix and record them (Cummins, 2026), and a workflow is a means to that end (Table 4).

**Table 4**

*Comparison of Chat-Based Use and a Workflow Approach*

| Issue | Chat-based LLM | Workflow approach |
| --- | --- | --- |
| Procedure | Instructions vary slightly across conversations | Fixed steps applied identically to every respondent |
| Context contamination | Earlier conversation affects later responses | Independent call for each respondent |
| Information sent to the LLM | Depends on what the researcher types; hard to verify afterward | Specified in the variable list and prompt; verifiable for each experiment |
| Output | Free text in varying formats | A predefined JSON format is validated, and invalid output is regenerated |
| Scale | Difficult to apply to large samples | All 2,590 respondents processed in one run |
| Records and reproducibility | Only the conversation log remains | Definitions, provided data, and outputs are stored for each experiment and can be rerun |

Whatever tool is used, the same procedure can be reproduced if the following four requirements are met.

- **Independent call per respondent.** The LLM is called separately for each respondent so that information or responses from one respondent do not carry over to the next.
- **Fixed information per experiment.** The variables sent to the LLM are specified in advance for each experiment, and no other values are sent. The observed responses to the items being generated, identifying information (including respondent IDs), and open-ended responses are not sent in any experiment.
- **Output validation.** The output is checked against the predefined format (JSON) and the range of response options, and is requested again if it does not conform.
- **Input and output records.** The provided data, prompts, settings, and outputs are stored for each experiment so that it can be rerun under the same conditions.

These procedures can be implemented with workflow tools that let researchers visually compose and record processing steps; one such tool, Agentria (Genesislab, 2026), was used in this study.

## Provided Data and Prompts

In this tutorial, *provided data* refers to the respondent information sent to the LLM when generating responses, as distinct from the data used to analyze the generated responses. Each respondent's data were sent with one item per line in the format "item name (item wording): value (meaning of the value)." For example, the second item of the self-esteem scale was shown as follows (prompts and data were in Korean; English translations are shown here and below).

```
- Self-esteem 2 (At times I think I am no good at all): 2 (somewhat untrue)
```

For numerically answered items, units were appended to the value (e.g., 151 cm), and nonresponse or "not applicable" was shown as "no response." Because the LLM could misread the direction of the response options if only values were sent, the meaning of each value was included, and the system prompt explained separately that, for negatively worded items (e.g., "I tend to feel that I am a failure"), the value indicates the degree of agreement with that statement.

The system prompt used the same template in all conditions, and only the description of the respondent data was added or removed depending on the condition. The template for Example 2 was as follows (the composition by condition is given in Appendix A, and the full prompts are available in the online materials; see the Open Practices Statement).

```
# Role
A digital twin that reproduces one real respondent, a seventh-grade student
who took part in the 2018 survey. From the given data, estimate how this
student would have answered the 16 academic engagement items.

# Items to answer: 16 academic engagement items
Response scale (1-4) and the meaning of each value, description of the
subscales, table of item names, wording, and response options

# Description of respondent data
Line format of the provided data, units, meaning of "no response",
note on negatively worded items, questions and response options by domain
```

```
# Input Data Format
21 lines of background information, 302 lines of the student's own responses

# Generate Response Rules
1. Use only the given data as evidence.
2. Base judgments on the attitudes, confidence, daily life, and relationships
   revealed in the student's own responses.
3. Read the wording of each of the 16 items and judge each item separately.
4. Do not decide answers on the basis of group stereotypes about gender,
   region, household finances, and the like.
5. Do not judge in natural language and then convert to a score; choose a
   position on the scale directly.

# OUTPUT
JSON with reason (rationale), thought (the student's thoughts in the first
person), and answers (response option numbers for the 16 items)
```

The rationale (`reason`) was requested in the output so that it could be used to check the generated data.

## Generation Settings

The model was GPT-6 Luna accessed through Amazon Bedrock, with reasoning effort set to low, temperature 0, and a maximum output of 8,192 tokens; calls were made on December 5–6, 2026. Each respondent was processed with a single call, and no repeated generation was performed. In Example 2, all 16 items were answered in one call. The generated data were analyzed with Mplus 8.3 (Muthén & Muthén, 2017), and the regression reference values were computed with Python 3.13 and scikit-learn 1.9.1.

## Conditions

What can be given to the LLM depends on the researcher's situation. If at least some items of the target scale were administered, those items can be provided (Example 1); if the target scale was not administered at all, only other responses from the same survey can be provided (Example 2). In both examples, comparison conditions that did not provide the student's own responses were also run. The conditions are listed in Table 5, and conditions added after inspecting the results are marked with †.

**Table 5**

*Conditions*

| Example | Condition | Data given to the LLM | Generated items | Role |
| --- | --- | --- | --- | --- |
| Example 1 | Experiment 1 | None | Dedication 3 | Comparison condition |
| Example 1 | Experiment 2 | Gender, grade | Dedication 3 | Comparison condition |
| Example 1 | Experiment 3 | Remaining three items of the same subscale (Dedication 1, 2, 4) | Dedication 3 | Configuration when part of the scale is available; adopted |
| Example 1 | Experiment 4 | Experiment 3 + 12 items of the other subscales | Dedication 3 | More information |
| Example 1 | Experiment 5 | Experiment 3 + Korean educational context | Dedication 3 | Shared context added |
| Example 1 | Experiment 6 | Remaining three items of the same subscale (Efficacy 2, 3, 4) | Efficacy 1 | Adopted configuration applied to another item |
| Example 2 | Experiment 7 (background condition) | 21 background items | All 16 items | Comparison condition |
| Example 2 | Experiment 8 (twin condition) | 21 background items + 302 student response items | All 16 items | Scale not administered |
| Example 2 | Experiment 9 (helplessness-added condition)† | Experiment 8 + 16 academic helplessness items | All 16 items | Related scale added |
| Example 2 | Experiment 10 (context-added condition)† | Experiment 9 + Korean educational context | All 16 items | Shared context added |

*Note.* Comparison conditions are conditions in which the student's own responses were not provided. † Condition added after inspecting the results. In the text and other tables, Experiments 7–10 are referred to by the names in parentheses.

In Example 1, the configuration of provided data was chosen by adding information one element at a time for Dedication 3 (Experiments 1–5), and the chosen configuration was then used to generate Efficacy 1 from another subscale (Experiment 6). Separating the item used to choose the configuration from the item used for the final evaluation prevented the prompt from being tuned to the evaluation item. Because the only responses of the student given to the LLM in Example 1 were a few items from the same scale, the output of Example 1 is referred to as *generated responses*, and the term *twin* is reserved for the conditions of Example 2, in which a wide range of the student's other responses was provided.

The twin condition of Example 2 provided 21 background items and 302 student response items. The student responses covered 35 domains—time use, emotional and psychological characteristics (life satisfaction, self-esteem, depression, grit, and others), delinquency, media use, activities, and relationships with friends, teachers, and parents—and 12 single items. The 21 background items were gender, province of the school and of residence, urbanicity, household income, subjective economic status, parents' education, employment, and occupation, household size, participation in and reasons for private tutoring, and monthly private tutoring expenses. Administrative and identifying variables, open-ended responses, composite variables, and the parents' own psychological items were excluded. In the twin, helplessness-added, and context-added conditions, the student responses given to the LLM included the items of the structural model's predictors, teacher relationship and parental autonomy support.

The 16 academic helplessness items were initially excluded because the scale is conceptually close to academic engagement. However, a researcher who has not administered the target scale may realistically use a related scale if one is available, so a condition adding these items was run after inspecting the results (helplessness-added condition†). In the observed data, the correlation between the academic helplessness item mean and the academic engagement total score was $-.63$, larger in absolute value than for any domain provided in the twin condition.

In the shared-context conditions (Experiment 5 and the context-added condition†), a summary of Korea's competitive college admissions and educational zeal, private tutoring, and the free-semester system (Appendix C) was added to the system prompt, together with the rule that "the context is a background shared by all respondents, and answers should not be shifted in one direction on the basis of the context alone." Because shared context adds the same information for every respondent, it is unlikely to change the rank order of respondents unless it interacts with individual information.

## Analysis and Evaluation Criteria

The generated data were evaluated in two respects. The first is how closely the generated responses agree with each respondent's observed responses (person-level agreement). The second is how closely models estimated from the generated data resemble those estimated from the observed data; this was further divided into item-level analyses, which use items as indicators, and score-level analyses, which use mean scores. The indicators and criteria are summarized in Table 6. Indicators that can be computed without observed responses are revisited in the section on checking generated data, and indicators that require observed responses were used only to examine whether the former corresponded to actual distortions.

**Table 6**

*Indicators and Criteria*

| Aspect | Indicators | Criterion | Observed responses required |
| --- | --- | --- | --- |
| Response distribution | Category frequencies, items with zero variance, standard deviation of scores | Proportion of extreme categories; presence of zero-variance items | No |
| Simple rule | Proportion of answers identical to the mean rule (Example 1) | A high proportion indicates no information beyond computing a mean | No |
| Rationale | Proportion of rationales stating that the answer cannot be determined | A high proportion indicates that the provided information is insufficient | No |
| Person-level agreement | Exact agreement, score correlation, standard deviation ratio | Compared with the modal baseline, the mean rule, and the regression reference | Yes |
| Item level | Convergence, matrix warnings, standardized loadings, residual variances, factor correlations, fit | Loadings of 1 or more, negative residual variances, or a non-positive-definite matrix indicate an improper solution; factor correlations of .90 or more call the distinctness of subscales into question | No (yes for comparison with the observed data) |
| Score level | Standardized path coefficients, explained variance ($R^2$) | Differences of .10 or more from the observed data are reported as differences | Yes |

### *Person-Level Agreement*

Agreement was evaluated with item-level exact agreement and, for subscale and total mean scores, with the Pearson correlation between generated and observed scores and the standard deviation ratio (generated ÷ observed). Exact agreement was compared with the *modal baseline*, which gives every student the most common answer. In Example 1, a further comparison was the *mean rule*, which takes as the answer the rounded mean of the student's responses to the remaining three items of the same subscale. For example, if a student answered Dedication 1, 2, and 4 with 3, 3, and 4, the mean-rule answer for Dedication 3 is 3. In Example 2, the *regression reference* consisted of the predictions of a regression model (ridge regression with five-fold cross-validation) trained on the observed academic engagement responses using the same items that were given to the LLM. Because these predictions require the observed academic engagement responses of some 2,000 other students, they are not available to a researcher who has not administered the target scale; they serve as a reference for the level attainable if responses to the target scale were available.

For Example 1, it was decided before running Experiment 1 that a configuration would be adopted only if adding information raised exact agreement by at least 2 percentage points with $p < .05$ in a McNemar test (McNemar, 1947) and did not lower the variance ratio (variance of generated responses ÷ variance of observed responses). At equal performance, sending less personal data to the LLM is preferable in terms of cost and privacy.

### *Item Level*

A four-factor confirmatory factor analysis (CFA) of academic engagement was estimated. The primary analysis treated the 4-point items as ordinal and used WLSMV estimation (Beauducel & Herzberg, 2006); the same model was also examined with the items treated as continuous and estimated with MLR. In Example 1, a one-factor model for the subscale containing the generated item and the four-factor model were estimated; in Example 2, the four-factor model was estimated.

In Example 2, a latent-variable structural model was additionally estimated in which teacher relationship and parental autonomy support were added as latent variables (Figure 1), using the same two estimators. No structural model was estimated in Example 1. Because only one of the 16 items is replaced with generated values in Example 1, the structural paths would be determined largely by the remaining 15 observed items, and problems with the generated item were expected to appear first in its loading and residual variance rather than in the paths. Example 1 therefore focused on how the generated item behaves within the measurement model.

### *Score Level†*

In Example 2, academic engagement was entered as subscale means or the total mean (observed variables) instead of latent variables, and structural models with the same predictors as the latent-variable model were estimated. Teacher relationship and autonomy support remained latent variables. This mean-score structural model was added after inspecting the results of the item-level models.

### *Criteria for Comparison With the Observed Data*

Because the observed and generated data come from the same 2,590 students, no statistical tests of parameter differences were conducted. Instead, a descriptive criterion was specified in advance: differences of .10 or more in standardized path coefficients, loadings, or factor correlations would be reported as differences. This criterion does not substitute for an equivalence test, and it was applied to the mean-score structural models after the results had been inspected.

# Results

Results are presented for Example 1 and then Example 2. For Example 1, the accuracy of one generated item is examined, along with its behavior in the measurement model under CFA. For Example 2, the results cover response distributions and person-level agreement, item-level CFA and latent-variable structural models, and mean-score structural models, in that order.

## Example 1: Accuracy and Confirmatory Factor Analysis of One Generated Item

### *Accuracy and the Mean Rule*

In the comparison condition with the item alone (Experiment 1), all 2,590 students received a 3, and Experiment 2, which added gender and grade, did not differ from the modal baseline in exact agreement (.476 vs. .478, McNemar $p = .33$). Experiment 3, which provided the three other items of the same subscale, raised agreement by 15.2 percentage points and was adopted; Experiment 4, which added the 12 items of the other subscales, raised agreement by a further 0.6 points and did not meet the criterion ($p = .24$). Experiment 5, which added the Korean educational context, did not increase agreement and reduced the variance ratio (Table 7).

**Table 7**

*Results by Experiment in Example 1*

| Experiment | Exact agreement | Difference from modal baseline | Variance ratio | Same answer as mean rule |
| --- | --- | --- | --- | --- |
| 1 (item only) | .478 | 0.0 pp | 0 | 61% |
| 2 (+ gender, grade) | .476 | −0.2 pp | .01 | 60% |
| 3 (+ three items of the same subscale) | .630 | +15.2 pp | .63 | 96% |
| 4 (+ 12 items of the other subscales) | .636 | +15.8 pp | .66 | 95% |
| 5 (Experiment 3 + educational context) | .627 | +14.9 pp | .54 | 90% |
| 6 (Efficacy 1, Experiment 3 configuration) | .711 | +28.9 pp | .87 | 97% |

*Note.* pp = percentage points. The modal baseline is .478 for Dedication 3 and .422 for Efficacy 1. Exact agreement of the mean rule is .635 for Dedication 3 and .709 for Efficacy 1. "Same

answer as mean rule" is the proportion of respondents whose generated answer equals the mean-rule value.

In Experiments 3 and 6, 96–97% of generated answers equaled the mean-rule value, and exact agreement was nearly the same as that of the mean rule. In this condition, where only a few items of the same scale were provided, the LLM appears to have obtained no information from the provided data beyond what computing a mean would give. In Experiment 5, responses shifted toward 3 (from 1,674 to 1,816 respondents answering 3), but the rationales did not mention the context.

### *Confirmatory Factor Analysis*

When the generated Efficacy 1 was entered into the measurement model, a problem that agreement rates did not reveal became visible (Table 8). In both the one-factor efficacy model and the four-factor model estimated with WLSMV, the standardized loading of the generated Efficacy 1 exceeded 1 (1.035 and 1.021), and its residual variance was negative (a Heywood case; Kolenikov & Bollen, 2012). With MLR, the one-factor model also showed a loading of 1.013 and a negative residual variance (−.025), and the loading in the four-factor model was .999. This appears to be because the generated values were matched almost exactly to the mean of the other three items, leaving no item-specific variation.

**Table 8**

*Measurement Models With Efficacy 1 Replaced by Generated Responses (WLSMV, Standardized Estimates)*

| Parameter | Original data | Efficacy 1 excluded | Generated Efficacy 1 |
| --- | --- | --- | --- |
| One-factor model: loading of Efficacy 1 | .92 | — | 1.04 |
| One-factor model: loadings of Efficacy 2–4 | .90 / .94 / .81 | .88 / .96 / .81 | .90 / .92 / .86 |
| Four-factor model: loading of Efficacy 1 | .89 | — | 1.02 |
| Four-factor model: loadings of Efficacy 2–4 | .89 / .94 / .86 | .86 / .94 / .87 | .90 / .93 / .88 |

| Parameter | Original data | Efficacy 1 excluded | Generated Efficacy 1 |
| --- | --- | --- | --- |
| Four-factor model: efficacy–dedication correlation | .592 | .616 | .595 |
| Four-factor model: efficacy–vigor correlation | .581 | .608 | .587 |
| Four-factor model: efficacy–absorption correlation | .700 | .725 | .700 |
| Four-factor model: CFI / TLI / RMSEA | .979 / .974 / .087 | .981 / .976 / .086 | .988 / .985 / .082 |
| Solution | Proper | Proper | Improper (negative residual variance of Efficacy 1) |

*Note.* Fit of the one-factor model: original data $\chi^2(2) = 49.1$, CFI = .999, RMSEA = .095; generated Efficacy 1 $\chi^2(2) = 184.4$, CFI = .999, RMSEA = .188. The model excluding Efficacy 1 has three items and zero degrees of freedom.

The correlations between efficacy and the other subscales were almost the same as in the original data. However, this can be known only by comparison with the observed data. What a researcher with only the generated data can see is the warning that a loading exceeded 1, and that the fit of the four-factor model was better with the generated data than with the original data (WLSMV CFI .988 vs. .979).

## Example 2: Response Distributions and Person-Level Agreement

### *Response Distributions*

In the background condition (Experiment 7), all 41,440 responses were 2 or 3, and every student received the same answer for Efficacy 2, Absorption 1, and Absorption 3 (Table 9). Of the rationales, 73% contained expressions to the effect that "the data alone do not tell" or "it is difficult to say." The twin condition (Experiment 8) used all four categories, but 1 and 4 accounted for only 4% of all responses (24% in the observed data), and 33% of rationales contained such expressions. Item means in the twin condition were at a level similar to the observed data, but the direction of differences varied across items; the largest difference was for Vigor 4 ("When I get up in the morning, I want to go to school for classes"), with an observed mean of 2.07 and a twin mean of 2.75.

**Table 9**

*Overall Response Distribution (16 Items × 2,590 Students = 41,440 Responses)*

| Data | 1 | 2 | 3 | 4 |
| --- | --- | --- | --- | --- |
| Observed (reference) | 5,167 | 16,178 | 15,458 | 4,637 |
| Background condition | 0 | 19,780 | 21,660 | 0 |
| Twin condition | 357 | 20,857 | 19,052 | 1,174 |
| Helplessness-added condition† | 738 | 19,310 | 19,965 | 1,427 |

### *Person-Level Agreement*

Twins given the students' own responses reproduced the students' relative positions much better than the condition given only background information (Table 10). The correlation for the total score rose from .17 to .69. However, all five correlations were lower than the regression reference, and the standard deviation ratios of .45–.63 indicate that scores spanned a narrower range than the observed scores. At the level of single items, the correlation between twin and observed responses averaged .38 (range .25–.65), and exact agreement (.514) was similar to the modal baseline (.501). Although agreement on individual items was low, differences between students were largely preserved in scores averaged over several items. In the helplessness-added condition (Experiment 9)†, the correlations increased (total .73) and exceeded those of a regression trained on the 16 academic helplessness items alone (total .69).

**Table 10**

*Correlations Between Generated and Observed Scores*

| Condition | Dedication | Vigor | Efficacy | Absorption | Total | SD ratio | Exact item agreement (mean) |
| --- | --- | --- | --- | --- | --- | --- | --- |
| Background condition | .12 | .05 | .18 | .10 | .17 | .27–.43 | .467 |
| Twin condition | .51 | .46 | .70 | .50 | .69 | .45–.63 | .514 |
| Helplessness-added condition† | .61 | .52 | .69 | .54 | .73 | .50–.71 | .529 |
| Regression reference (background) | .20 | .16 | .36 | .23 | .28 | — | .505 |

| Condition | Dedication | Vigor | Efficacy | Absorption | Total | SD ratio | Exact item agreement (mean) |
| --- | --- | --- | --- | --- | --- | --- | --- |
| Regression reference (twin provided data) | .62 | .61 | .74 | .60 | .74 | — | .528 |
| Regression reference (twin provided data + helplessness)† | .71 | .68 | .75 | .64 | .79 | — | — |

*Note.* The modal baseline for exact item agreement is .501.

### ***Extreme Scores and Group Differences***

Twin scores were shrunk from both extremes toward the center. The 131 students with an observed total score of 1.5 or lower received a mean twin score of 2.06, and the 117 students with an observed total score of 3.5 or higher received a mean twin score of 3.05 (Figure 2). Response styles in which a student consistently gives the same number, such as students whose observed responses were 4 on all 16 items or 1 on nearly all of them, were not reproduced by the twins (Table 11).

**Figure 2**

*Observed and Twin Mean Scores by Observed Total Score Band (Twin Condition)*

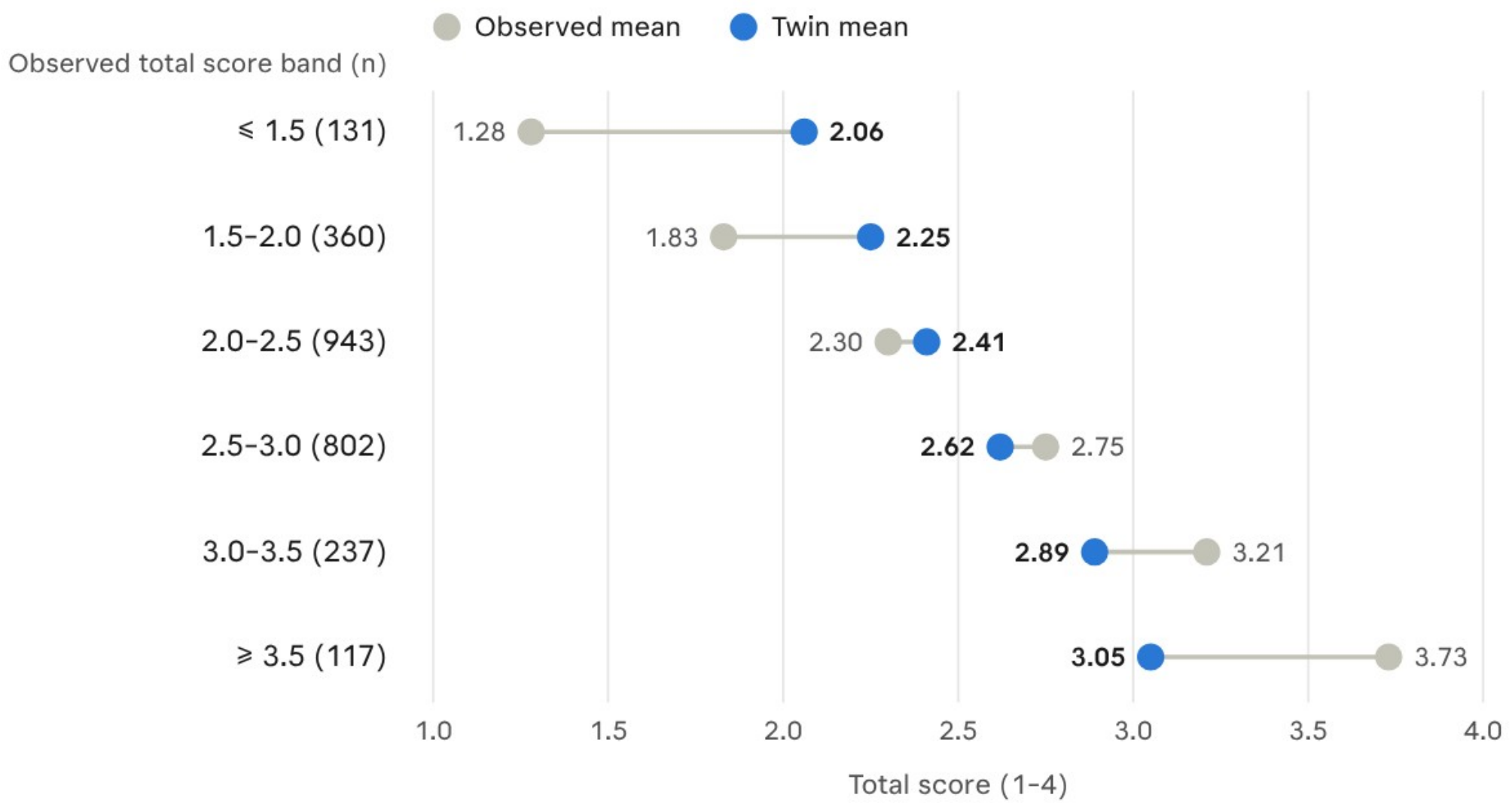

*Note.* Students were grouped by observed total score, and the mean observed score and the mean twin score were compared within each band.

**Table 11**

*Cases From the Twin Condition*

| Case | Observed responses (16 items) | Twin responses | Twin rationale (summary) |
| --- | --- | --- | --- |
| High agreement (total 2.44 vs. 2.44; 14 items agree) | 3333222232232232 | 2333222232332232 | Confident in and satisfied with grades, but little self-study time and low grit; efficacy judged moderate and vigor and absorption weak |
| Overestimated (1.12 vs. 2.50) | 2111111211111111 | 3333222322332232 | Satisfaction with school life, college and career goals, and attending a private academy taken as signs of valuing study |
| Underestimated (4.00 vs. 2.12) | 4444444444444444 | 2332222311222232 | Long study time but very low grades and grade satisfaction, so confidence judged low |

Group differences were only partly reproduced (Appendix D). The twins largely reproduced the direction and size of the gender difference (total score Cohen's $d$: observed −.18, twin −.17, female − male), but an urbanicity difference that was nearly absent in the observed data appeared in the twin data (large city − town/township: observed .07, twin .18). In the background condition, the gender difference was in the direction opposite to the observed data (.16).

In the context-added condition (Experiment 10)†, 85% of students received a different answer on at least one item (13% of item responses), but the score correlations did not differ from those of the helplessness-added condition (total .72), and none of the 2,590 rationales mentioned the free-semester system, educational zeal, or college admissions.

## Example 2: Item-Level Analyses—Confirmatory Factor Analysis and Latent-Variable Structural Models

### *Confirmatory Factor Analysis*

The measurement model was not estimated for the background condition (Experiment 7) because three items had zero variance. The four-factor CFA of the twin condition (Experiment 8) behaved differently depending on the estimator (Table 12). Under WLSMV, fit was better than in the observed data (CFI .998 vs. .979), but the solution was improper. There were 10 sample-correlation warnings indicating that the polychoric correlation between two items was estimated at or near 1 (six at 1.000 and four at .986–.994), the standardized loading of Efficacy 3 was 1.002 with a negative residual variance, and the latent variable covariance matrix was not positive definite. Under MLR, a proper solution was obtained without warnings, but fit was much worse than in the observed data (CFI .785 vs. .959; RMSEA .135 vs. .057).

**Table 12**

*Four-Factor Confirmatory Factor Analysis by Estimator (Standardized Estimates)*

| Index | Observed (WLSMV) | Twin (WLSMV) | Observed (MLR) | Twin (MLR) |
| --- | --- | --- | --- | --- |
| $\chi^2(98)$ | 2,038.2 | 888.5 | 929.8 | 4,752.3 |
| RMSEA | .087 | .056 | .057 | .135 |
| CFI / TLI | .979 / .974 | .998 / .997 | .959 / .949 | .785 / .737 |
| Range of loadings | .67–.94 | .70–1.00 | .57–.93 | .31–.99 |
| Range of factor correlations | .58–.76 | .88–.98 | .54–.71 | .66–.95 |
| Solution | Proper | Improper | Proper | Proper |

Under both estimators, the correlations among subscales were generally higher than in the observed data. Under WLSMV, all six pairs were larger by .10 or more, and the dedication–efficacy correlation rose from .59 to .96 (Figure 3). Under MLR, dedication–efficacy (.56 → .95) and vigor–absorption (.68 → .88) also rose sharply, but dedication–vigor fell from .71 to .67, so the change was not uniform. Vigor 1 and Vigor 2 had loadings of .99 even under MLR, which appears to reflect nearly identical answers to the two items (99.2% of students in the twin condition received the same answer on both).

**Figure 3**

*Factor Correlations in the Observed Data and the Twin Condition*

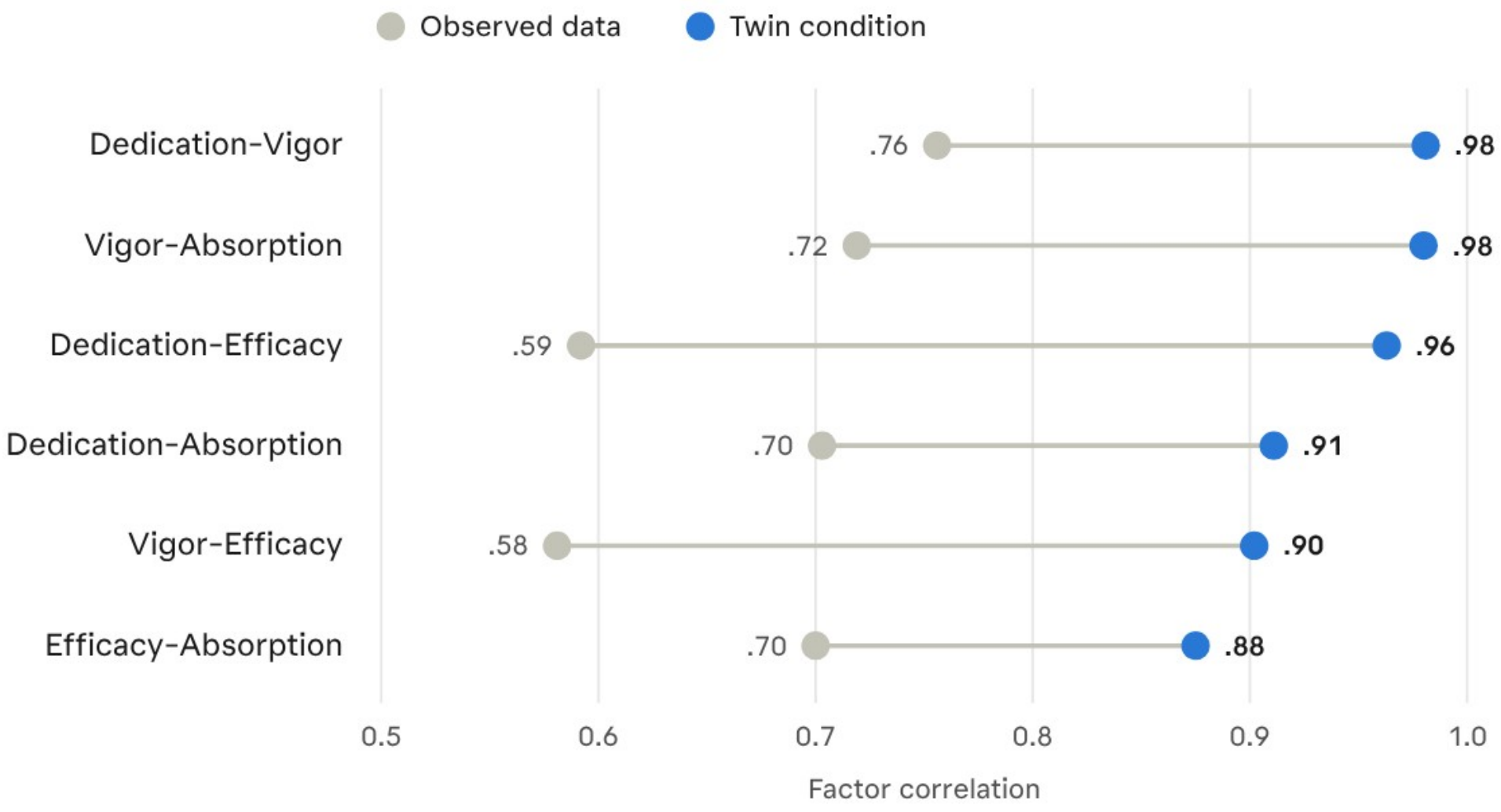

*Note.* Four-factor confirmatory factor analysis, WLSMV standardized estimates.

For the helplessness-added condition (Experiment 9)† and the context-added condition (Experiment 10)†, WLSMV estimation did not converge or produced no estimates, respectively. Under MLR, estimation terminated but with a warning that standard errors may not be trustworthy, and fit was very poor (CFI .774 and .602). The more information was provided and the higher the correlation with observed scores, the more unstable the item-level model became.

### *Latent-Variable Structural Model*

In the latent-variable structural model in which teacher relationship and autonomy support predict the four academic engagement subscales (Figure 1), the direction and significance of all paths matched the observed data under both estimators (Table 13). Most paths in the twin condition were larger than in the observed data, as was the explained variance. However, because the measurement part of the WLSMV solution was improper, these estimates are for reference only, and the MLR estimates should be considered together with the poor fit of the measurement model.

**Table 13**

*Standardized Path Coefficients of the Latent-Variable Structural Model*

| Path | Observed (WLSMV) | Twin (WLSMV) | Observed (MLR) | Twin (MLR) |
| --- | --- | --- | --- | --- |
| Teacher relationship → Dedication | .34 | .41 | .35 | .41 |
| Teacher relationship → Vigor | .33 | .44 | .30 | .34 |
| Teacher relationship → Efficacy | .40 | .49 | .36 | .45 |
| Teacher relationship → Absorption | .37 | .45 | .36 | .41 |
| Autonomy support → Dedication | .26 | .26 | .23 | .24 |
| Autonomy support → Vigor | .15 | .27 | .15 | .16 |
| Autonomy support → Efficacy | .08 | .20 | .09 | .18 |
| Autonomy support → Absorption | .12 | .20 | .12 | .17 |
| $R^2$ (Dedication / Vigor / Efficacy / Absorption) | .27 / .18 / .20 / .19 | .34 / .38 / .37 / .33 | .24 / .15 / .16 / .18 | .31 / .18 / .30 / .26 |

*Note.* All paths $p < .001$. Fit: WLSMV observed RMSEA = .070, CFI = .950; twin RMSEA = .066, CFI = .974. MLR observed RMSEA = .050, CFI = .918; twin RMSEA = .072, CFI = .851.

## Example 2: Score-Level Analyses—Mean-Score Structural Models†

### *Ordinal Estimation (WLSMV)*

The structural models in which academic engagement entered as subscale mean scores (observed variables) yielded proper solutions in all conditions, with fit similar to that for the observed data (Table 14). In the twin condition (Experiment 8), paths were larger than in the observed data by .02–.10. Applying the predefined descriptive criterion ($|\Delta| \geq .10$), one of the 10 paths, autonomy support → efficacy (+.10), met the criterion. The direction and significance of the paths, and the finding that the effect of teacher relationship exceeded that of autonomy support for all four subscales, matched the observed data. However, $R^2$ was higher by .05–.14, and the residual correlations among mean scores were also larger than in the observed data. In the helplessness-added (Experiment 9)† and context-added (Experiment 10)† conditions, the paths from teacher relationship to academic engagement were similar to or slightly larger than in the observed data, and the inflation of the paths from autonomy support to academic engagement (+.03 to +.13) remained nearly unchanged. In the background condition (Experiment 7), the paths from teacher relationship to academic engagement were small (.07–.10), as were those from autonomy support to academic engagement (−.01 to .04). The scores generated in the background condition correlated only .17 with the observed scores and captured almost none of the differences between students, so these data were hardly usable for a structural model.

**Table 14**

*Standardized Path Coefficients of the Mean-Score Structural Models (WLSMV)†*

| Path | Observed | Background condition | Twin condition | Helplessness-added condition | Context-added condition |
| --- | --- | --- | --- | --- | --- |
| Teacher relationship → Dedication | .31 | .10 | .35 | .33 | .35 |
| Teacher relationship → Vigor | .32 | .07 | .36 | .34 | .36 |
| Teacher relationship → Efficacy | .35 | .08 | .43 | .41 | .41 |
| Teacher relationship → Absorption | .33 | .08 | .40 | .37 | .41 |
| Autonomy support → Dedication | .23 | .02 | .25 | .26 | .26 |
| Autonomy support → Vigor | .14 | .00 | .24 | .24 | .24 |
| Autonomy support → Efficacy | .09 | .04 | .20 | .21 | .22 |
| Autonomy support → Absorption | .11 | −.01 | .19 | .19 | .19 |
| Teacher relationship → Total | .40 | .10 | .43 | .40 | .42 |
| Autonomy support → Total | .17 | .015 | .25 | .25 | .25 |
| $R^2$ (Dedication / Vigor / Efficacy / Absorption) | .21 / .16 / .16 / .16 | .01 / .01 / .01 / .01 | .26 / .27 / .30 / .26 | .26 / .25 / .29 / .24 | .27 / .27 / .30 / .28 |
| $R^2$ (Total) | .25 | .01 | .34 | .32 | .34 |
| Residual correlations among mean scores | .40–.54 | .37–.77 | .58–.74 | .59–.80 | .58–.81 |
| RMSEA / CFI (subscale mean model) | .091 / .934 | .080 / .953 | .094 / .929 | .093 / .930 | .092 / .930 |

*Note.* Teacher relationship and autonomy support are latent variables with ordinal indicators. In the background condition, all paths from autonomy support to academic engagement had $p > .05$; all other paths in all conditions had $p < .01$. Differences between paths were computed from unrounded estimates. RMSEA / CFI of the total mean model: observed .097 / .944,

background .094 / .950, twin .099 / .943, helplessness-added .098 / .943, context-added .098 / .944.

### ***Continuous Estimation (MLR)***

The score-level results hardly changed with the estimator (Table 15). Under MLR, the twin paths were also larger than the observed paths by .02–.08, and none met the criterion ($|\Delta| \geq .10$). The explained variance of the total score was .24 in the observed data and .32 in the twin condition. In the background condition, the paths from autonomy support to academic engagement were again all nonsignificant under MLR.

**Table 15**

*Mean-Score Structural Models by Estimator (Observed Data and Twin Condition)*

| Path | Observed (WLSMV) | Twin (WLSMV) | Observed (MLR) | Twin (MLR) |
| --- | --- | --- | --- | --- |
| Teacher relationship → Dedication | .31 | .35 | .32 | .36 |
| Teacher relationship → Vigor | .32 | .36 | .32 | .38 |
| Teacher relationship → Efficacy | .35 | .43 | .35 | .43 |
| Teacher relationship → Absorption | .33 | .40 | .33 | .40 |
| Autonomy support → Dedication | .23 | .25 | .22 | .24 |
| Autonomy support → Vigor | .14 | .24 | .14 | .21 |
| Autonomy support → Efficacy | .09 | .20 | .09 | .17 |
| Autonomy support → Absorption | .11 | .19 | .11 | .16 |
| Teacher relationship → Total | .40 | .43 | .40 | .44 |
| Autonomy support → Total | .17 | .25 | .16 | .22 |
| $R^2$ (Total) | .25 | .34 | .24 | .32 |

*Note.* Under both estimators, all paths in the observed data and the twin condition had $p < .001$.

## A Procedure for Checking Generated Data Without Observed Responses

A researcher who has no observed responses to the target scale cannot directly check how far the generated data depart from reality. However, many of the distortions revealed by comparison with the observed responses in the Results also appeared in indicators that can be computed from the generated data alone. On this basis, this section sets out, in order, what a researcher can check before using generated data in SEM research. Each step rests on what was observed in these examples, and whether the same criteria apply to other data and models requires further examination. Table 16 shows the result of applying the procedure to each condition in the examples; all columns except the rightmost can be computed without observed responses.

**Table 16**

*Indicators Checked in the Generated Data by Condition and Results of Comparison With Observed Responses*

| Condition | Response distribution | Simple rule and rationale | Item-level model | Mean-score structural model | Result confirmed with observed responses |
| --- | --- | --- | --- | --- | --- |
| Example 1, Experiments 3 and 6 | Variance ratio .63, .87 | Same answer as mean rule 96%, 97% | Loading of generated item 1.02–1.04; improper solution | Not applicable | Agreement no different from the mean rule |
| Example 2, background condition | Only 2 and 3 used; three zero-variance items | "Cannot be determined" 73% | Not estimable | Proper solution; paths .10 or smaller | Score correlation .17; paths underestimated |
| Example 2, twin condition | 1 and 4 in 4% of responses | "Cannot be determined" 33% | WLSMV improper; MLR poor fit; inflated factor correlations | Proper solution | Score correlation .69; paths inflated by .02–.10; same conclusions |
| Helplessness-added condition† | 1 and 4 in 5% of responses | — | WLSMV did not converge; MLR very poor fit | Proper solution | Score correlation .73; paths from autonomy support to academic engagement inflated |
| Context-added condition† | 1 and 4 in 5% of responses | Context mentioned in 0 rationales; responses changed for 85% | WLSMV produced no estimates; MLR very poor fit | Proper solution | Score correlation .72; no different from the helplessness-added condition |

## Step 1: Check the Response Distribution

First, check the category frequencies of the generated responses and the standard deviation of each item. An item for which all respondents received the same answer does not distinguish respondents and cannot be included in a measurement model. If the proportion of extreme categories is much lower than in prior studies or publicly available survey data using the same scale, the responses have collapsed toward the middle, and the variance of scores is likely to be smaller than in reality. In the twin condition of this example, the extreme categories accounted for 4% of all responses, compared with 24% in the observed data, and in the background condition all respondents received the same answer on three items.

## Step 2: Compare With a Simple Rule

If some items of the scale were provided to the LLM, compute how often the generated answer equals the rounded mean of the provided items. If this proportion is very high, the LLM has added no information beyond computing a mean, and the result is not much different from mean substitution. In this case, the generated item is too strongly tied to the other items, and its loading in the measurement model can exceed 1. In Example 1, 96–97% of the generated answers equaled the mean-rule value, and the standardized loading of the generated item exceeded 1.

## Step 3: Check the Rationales

If the LLM was asked to output a rationale, check the proportion of rationales containing expressions such as "the data alone do not tell" or "it is difficult to say." A high proportion can be taken as a signal that the provided information was insufficient for the judgment. In the present example, this proportion was 73% in the background condition and 33% in the twin condition, and the correlation with observed scores was also much lower in the background condition (.17 vs. .69). It is difficult, however, to regard the rationales as revealing the actual causes of the responses. When context information was added, 85% of students received a different answer, but no rationale mentioned the context.

## Step 4: Item-Level Confirmatory Factor Analysis

Next, conduct a CFA with the generated items and check three things. First, check whether the solution is proper. A solution is improper if estimation does not converge, a standardized loading exceeds 1, a residual variance is negative, or there is a warning that a covariance matrix is not positive definite (Chen et al., 2001; Kolenikov & Bollen, 2012). Under ordinal estimation, also check for warnings that the polychoric correlation between two items is close to 1. Such warnings can signal that the generated responses contain almost no item-specific variation. Second, check the correlations among subscales. Correlations of .90 or higher suggest that the subscales are not distinguishable. Third, do not judge the quality of the generated data by fit alone. In the twin condition of this example, fit was better than in the observed data under ordinal estimation (WLSMV) and worse under continuous estimation (MLR). It is therefore advisable to analyze the data with both estimators and check whether the results are consistent. In the twin condition, the WLSMV solution was improper, and the correlations among subscales were .88–.98, higher than in the observed data (.58–.76).

## Step 5: Decide on the Analysis Level

If the CFA solution is proper and the correlations among subscales are not excessively high, a latent-variable structural model can be considered. Otherwise, the item-level measurement model should not be interpreted, and a score-level analysis that enters subscale or total means as observed variables can be considered. In this example, the twin condition did not yield a proper solution at the item level, but in the mean-score structural model, the direction, significance, and rank order of the path sizes matched the observed data under both estimators.

Even at the score level, three cautions apply. First, path coefficients and explained variance may be larger than in reality. In this example, the twin paths were larger than the observed paths by .02–.10. Effect sizes are therefore best interpreted as provisional until confirmed with observed data. Second, interpretations that compare subscales, such as which subscale is predicted more strongly, are best avoided. In the generated data, the correlations among subscales and the residual correlations among mean scores were larger than in the observed data. Third, because mean scores do not model measurement error, paths are estimated somewhat smaller than in latent-variable models even for the same data (e.g., teacher relationship → dedication in the observed data: .34 in the latent-variable model and .31 in the mean-score model). When comparing results with other studies, check that the models are at the same analysis level.

## What This Procedure Cannot Detect

Some distortions remain undetected even after all of the above steps. In this example, how much larger the paths were than in reality, the appearance in the generated data of an urbanicity difference that was nearly absent in the observed data, and the failure to reproduce response styles in which every item receives the same number could be known only by comparison with observed responses. Where possible, administering the target scale to at least some respondents and comparing their generated and observed responses is the most direct way to detect such distortions.

## Reporting

Studies that use generated responses should report information on generation and analysis so that the results can be reproduced and evaluated. For generation, this can include the model name and version, access route, dates of the calls, reasoning effort and temperature, number of generations per respondent, the list of variables sent to the LLM and the full prompts for each experiment, and the information that was not sent (identifying information, open-ended responses, and so on). For analysis, this can include the distinction between planned analyses and analyses added after inspecting the results, comparison benchmarks such as the modal baseline or simple rules, response distributions and standard deviations, the propriety of measurement-model solutions and warning messages, the estimators, and the chosen analysis level and its rationale.

# Discussion

## Summary

This tutorial used Korean youth panel data to demonstrate a procedure for generating scale responses with an LLM, checking the resulting data in structural equation models, and deciding on the analysis level. In Example 1, where only a few items of the same scale were provided, the generated answers were nearly identical to the mean rule, and the loading of the generated item exceeded 1. In Example 2, twins given a wide range of the students' other responses reproduced much of the variation between students, but in the item-level measurement model the correlations among subscales rose, and depending on the estimator, improper solutions or poor fit appeared. In structural models estimated with mean scores, the substantive conclusions matched the observed data under both estimators, although the effects were somewhat larger. These results were consistent in direction with the distortions outlined in the Background section: variance shrinkage, exaggerated relations among variables, and the absence of item-specific error.

Whether generated scale responses can be used in SEM research must be answered together with the question "at what level?" In this example, the item-level measurement structure was not reproduced, and the score-level structural relations retained their direction but were exaggerated in size. Moreover, both agreement rates and fit indices could mislead judgments about the quality of the generated data. In particular, fit appeared better than in reality under ordinal estimation and worse under continuous estimation, moving in opposite directions depending on the estimator. Checks familiar to psychometric researchers—solution propriety, loadings, and factor correlations—are therefore all the more important for generated data, and in this example these indicators could be computed without observed responses while still corresponding to the actual distortions.

The contribution of this tutorial lies in demonstrating, with real panel data, the full process from LLM response generation to measurement and structural model analysis, and in directly comparing the generated data with the same respondents' observed responses at both the item level and the score level. On this basis, the tutorial has presented a procedure by which researchers without responses to the target scale can check to what level generated data can be used. As attempts to use LLM-generated responses in research increase, this tutorial is intended to serve as a starting point for judging the scope of such use.

## Relation to Prior Research

Consistent with the variance shrinkage and homogenization of LLM responses reported previously (Bisbee et al., 2024; Li et al., 2025; Peng et al., 2026), improper item-level solutions and elevated correlations among subscales were observed in these examples. Lukauskas and Šarkauskaitė (2026) reported that the indirect effect in a mediation model was larger with personas than in human data; in this example, too, paths were exaggerated for twins given the respondents' own responses. Lehtonen and Buder-Gröndahl (2026) reported that the factor structure was retained when 50% or more of a respondent's own responses were provided. In Example 1, when one item was generated from three items of the same subscale, its loading exceeded 1; because the number of generated items and the unit of analysis differ, the two results cannot be compared directly. Nevertheless, this result suggests that the propriety of the solution for each generated item should be checked separately even when the overall factor structure is retained.

## Interpreting Shared Context Information

In this example, the Korean educational context shared by all respondents did not improve accuracy in either example and did not appear in the rationales. Zhang and Ma (2026) likewise reported that contextual cues about time and social events hardly changed the accuracy of digital twins. These results should not, however, be generalized to the effect of context information in general. By design, shared context is unlikely to change the rank order of respondents; in this example, 318 items of individual information had already been provided; and ways of linking context to individual information were not tested (e.g., providing, for each respondent, whether the relevant policy was implemented in that respondent's region).

## Limitations and Future Research

The results of this tutorial demonstrate a procedure with one data set and one model, and the numbers may differ for other models and scales. In particular, because commercial models are updated without notice (Bisbee et al., 2024), the checking procedure should be reapplied whenever the model or the scale changes.

LLMs can also flatten or misportray groups (Wang et al., 2025). In this example, too, an urbanicity difference that was nearly absent in the observed data appeared in the twin data. Examining accuracy and measurement invariance by subgroup is a task for future research.

This example focused on scale scores and structures among variables. In studies where the opinions of individual respondents are themselves of interest, such as support for a policy and the reasons for it, a digital twin approach that provides respondents' own responses may be more useful. In this example, too, providing respondents' own responses reproduced differences between respondents far better than providing only background information, and studies have reported predicting a person's opinion responses from that person's other responses or interview data (Kim & Lee, 2024; Park et al., 2024). However, because the rationales in this example did not reveal why responses changed, interpreting generated reasons as respondents' actual reasons would require separate validation. The checking procedure of this tutorial could also be applied in such uses.

## Ethical Considerations

Twins do not replace the voices of real people. Generated responses must not be presented as the opinions of actual respondents, and generated data must not be reported without disclosing that they were generated. The student thoughts (`thought`) written by a twin are likewise sentences inferred from data, not the student's actual thoughts. Because respondents' data are sent to an external LLM service during generation, identifying information should not be sent, and the terms of use of the data provider must be observed, particularly when the data concern minors.

# Declarations

**Funding.** No external funding was received for this study. Token costs for the LLM calls were covered by the author's employer, Genesislab.

**Conflicts of interest/Competing interests.** The author is employed by Genesislab, the developer of Agentria, the workflow tool used in this study.

**Ethics approval.** This study is a secondary analysis of de-identified data from the Korean Children and Youth Panel Survey 2018, obtained from the National Youth Policy Institute's data archive under its terms of use. No new data were collected, and no identifying information was sent to the LLM.

**Consent to participate.** Consent for participation in KCYPS 2018 was obtained by the National Youth Policy Institute at the time of data collection.

**Consent for publication.** Not applicable.

**Availability of data and materials.** The KCYPS 2018 data are available from the Korean Children and Youth Data Archive of the National Youth Policy Institute upon application and cannot be redistributed by the author. The full system prompts, user message templates, and model settings for each condition and the Mplus input files are available at https://doi.org/10.5281/zenodo.24940877.

**Code availability.** The Mplus input files for all reported models and the Python script used to compute the agreement indices and regression reference values are available at https://doi.org/10.5281/zenodo.24940877.

**Authors' contributions.** Yoona Jang: conceptualization, methodology, formal analysis, investigation, writing—original draft, writing—review and editing.

**Use of generative AI in manuscript preparation.** Generative AI (Claude, Anthropic) was used to assist with drafting, editing, and translating the manuscript from Korean into English. The author reviewed all content and takes full responsibility for it. The use of GPT-6 Luna to generate scale responses is part of the study design and is described in the Method section.

# Open Practices Statement

The KCYPS 2018 data are available from the Korean Children and Youth Data Archive (https://www.nypi.re.kr/archive) upon application; raw data and item-level responses, including the generated responses, are not shared because they derive from these data. The prompts and model settings for each condition, the Mplus input files for all reported models, and the analysis script for the agreement indices and regression reference values are available at https://doi.org/10.5281/zenodo.24940877. The adoption criterion for Example 1 and the analysis plan for Example 2 were specified before generation but were not preregistered. Analyses and conditions added after inspecting the results are marked with † in the text and tables.

# References

Argyle, L. P., Busby, E. C., Fulda, N., Gubler, J. R., Rytting, C., & Wingate, D. (2023). Out of one, many: Using language models to simulate human samples. *Political Analysis*, *31*(3), 337–351. https://doi.org/10.1017/pan.2023.2

Baraldi, A. N., & Enders, C. K. (2010). An introduction to modern missing data analyses. *Journal of School Psychology*, *48*(1), 5–37. https://doi.org/10.1016/j.jsp.2009.10.001

Beauducel, A., & Herzberg, P. Y. (2006). On the performance of maximum likelihood versus means and variance adjusted weighted least squares estimation in CFA. *Structural Equation Modeling*, *13*(2), 186–203. https://doi.org/10.1207/s15328007sem1302_2

Bisbee, J., Clinton, J. D., Dorff, C., Kenkel, B., & Larson, J. M. (2024). Synthetic replacements for human survey data? The perils of large language models. *Political Analysis*, *32*(4), 401–416. https://doi.org/10.1017/pan.2024.5

Chen, F., Bollen, K. A., Paxton, P., Curran, P. J., & Kirby, J. B. (2001). Improper solutions in structural equation models: Causes, consequences, and strategies. *Sociological Methods & Research*, *29*(4), 468–508. https://doi.org/10.1177/0049124101029004003

Cho, K.-P. (2025). The mediating effects of academic engagement and academic resilience on the relationship between perceived parental autonomy support and academic self-efficacy of middle school students [in Korean]. *Global Creative Leader: Education & Learning*, *15*(3), 1–22. https://doi.org/10.34226/gcl.2025.15.3.1

Cummins, J. (2026). The threat of analytic flexibility in using large language models to simulate human data. *Advances in Methods and Practices in Psychological Science*. https://doi.org/10.1177/25152459261461505

Genesislab. (2026). *Agentria* [Computer software]. https://agentria.ai

Jeong, H.-W. (2021). Structural relationship among peer relationship, student–teacher relationship and academic engagement of middle school students: Focusing on mediating effects of self-esteem [in Korean]. *Journal of Learner-Centered Curriculum and Instruction*, *21*(3), 1279–1298. https://doi.org/10.22251/jlcci.2021.21.3.1279

Kim, J., & Lee, B. (2024). *AI-augmented surveys: Leveraging large language models and surveys for opinion prediction* (arXiv:2305.09620v3). arXiv. https://doi.org/10.48550/arXiv.2305.09620

Kolenikov, S., & Bollen, K. A. (2012). Testing negative error variances: Is a Heywood case a symptom of misspecification? *Sociological Methods & Research*, *41*(1), 124–167. https://doi.org/10.1177/0049124112442138

Ku, C.-T., Hsu, C., Huang, P.-C., Liu, F. C., Cheng, I.-L., & Kang, Y. (2026). *Silicon sampling via cross-survey transfer* (arXiv:2607.03091). arXiv. https://arxiv.org/abs/2607.03091

Lee, J.-Y., & Lee, S.-M. (2012). The development and validation of Korean Academic Engagement Inventory (KAEI) [in Korean]. *The Korean Journal of Educational Methodology Studies*, *24*(1), 131–147. https://doi.org/10.17927/tkjems.2012.24.1.131

Lehtonen, E., & Buder-Gröndahl, T. (2026). *LLMs as survey respondents: Comparison to simple semantic baselines* (arXiv:2610.29645). arXiv. https://arxiv.org/abs/2610.29645

Li, D., Li, L., & Qiu, H. S. (2025). *ChatGPT is not A Man but Das Man: Representativeness and structural consistency of silicon samples generated by large language models* (arXiv:2507.02919). arXiv. https://arxiv.org/abs/2507.02919

Lukauskas, M., & Šarkauskaitė, V. (2026). *Plausible but not valid: A psychometric audit of LLMs as synthetic survey respondents* (arXiv:2608.14606). arXiv. https://arxiv.org/abs/2608.14606

McNemar, Q. (1947). Note on the sampling error of the difference between correlated proportions or percentages. *Psychometrika*, *12*(2), 153–157. https://doi.org/10.1007/BF02295996

Ministry of Education. (2017, November 6). *Plan for the expansion and development of the free-semester system in middle schools* [Press release, in Korean].

Muthén, L. K., & Muthén, B. O. (2017). *Mplus user's guide* (8th ed.). Muthén & Muthén.

National Youth Policy Institute. (2018). *Korean Children and Youth Panel Survey 2018: Seventh-grade panel, Wave 1* [Data set]. Korean Children and Youth Data Archive. https://www.nypi.re.kr/archive

Park, J. S., Zou, C. Q., Shaw, A., Hill, B. M., Cai, C., Morris, M. R., Willer, R., Liang, P., & Bernstein, M. S. (2024). *Generative agent simulations of 1,000 people* (arXiv:2411.10109). arXiv. https://doi.org/10.48550/arXiv.2411.10109

Peng, T., Brucks, M., Gui, G., Merlau, D. J., Fan, G. J., Ben Sliman, M., Johnson, E. J., Althenayyan, A., Bellezza, S., Donati, D., Fong, H., Friedman, E., Guevara, A., Hussein, M., Jerath, K., Kogut, B., Kumar, A., Lane, K., Li, H., … Toubia, O. (2026). Digital twins are funhouse mirrors: Five systematic distortions. *Science Advances*, *12*(36), Article eaeh8260. https://doi.org/10.1126/sciadv.aeh8260

Roorda, D. L., Koomen, H. M. Y., Spilt, J. L., & Oort, F. J. (2011). The influence of affective teacher–student relationships on students' school engagement and achievement: A meta-analytic approach. *Review of Educational Research*, *81*(4), 493–529. https://doi.org/10.3102/0034654311421793

Ryan, R. M., & Deci, E. L. (2000). Self-determination theory and the facilitation of intrinsic motivation, social development, and well-being. *American Psychologist*, *55*(1), 68–78. https://doi.org/10.1037/0003-066X.55.1.68

Schaufeli, W. B., Martínez, I. M., Pinto, A. M., Salanova, M., & Bakker, A. B. (2002). Burnout and engagement in university students: A cross-national study. *Journal of Cross-Cultural Psychology*, *33*(5), 464–481. https://doi.org/10.1177/0022022102033005003

Skinner, E. A., & Belmont, M. J. (1993). Motivation in the classroom: Reciprocal effects of teacher behavior and student engagement across the school year. *Journal of Educational Psychology*, *85*(4), 571–581. https://doi.org/10.1037/0022-0663.85.4.571

Statistics Korea & Ministry of Education. (2019, March 12). *Results of the 2018 survey on private education expenditures in elementary, middle, and high schools* [Press release, in Korean].

Statistics Korea & Ministry of Gender Equality and Family. (2019, May 1). *2019 youth statistics* [Press release, in Korean].

Vasquez, A. C., Patall, E. A., Fong, C. J., Corrigan, A. S., & Pine, L. (2016). Parent autonomy support, academic achievement, and psychosocial functioning: A meta-analysis of research. *Educational Psychology Review*, *28*(3), 605–644. https://doi.org/10.1007/s10648-015-9329-z

Wang, A., Morgenstern, J., & Dickerson, J. P. (2025). Large language models that replace human participants can harmfully misportray and flatten identity groups. *Nature Machine Intelligence*, *7*(3), 400–411. https://doi.org/10.1038/s42256-025-00986-z

Zhang, Y., & Ma, Z. (2026). *Psychometric comparability of LLM-based digital twins* (arXiv:2601.14264). arXiv. https://arxiv.org/abs/2601.14264

# Appendix A: Prompt Composition in Example 2

The system prompt used the same template in all four conditions, and only the description of the respondent data was added or removed depending on the condition (Table A1).

**Table A1**

*Composition of the System Prompt in Example 2*

| Part | Content | Differences by condition |
| --- | --- | --- |
| Role | A digital twin reproducing one seventh-grade student who took part in KCYPS 2018 | Background condition states that only background information is given |
| Korean educational context | The text summarized in Appendix C | Context-added condition only |
| Items to answer | Academic engagement response scale, subscale descriptions, table of the 16 items (item names Dedication 1 to Absorption 4, wording, response options) | Same |
| Description of respondent data | Line format of the provided data, units, meaning of "no response," grade | Note on negatively worded items in all conditions except the background condition |
| Background information | Names and questions of the 21 background items | Same |
| Student's own responses | Questions and response options by domain (35 domains), questions of the 12 single items | Absent in the background condition; academic helplessness domain added in the helplessness-added and context-added conditions |
| Input format | 21 background lines, 302 student response lines (318 in the helplessness-added and context-added conditions) | Number of lines by condition |
| Response rules | Use only the given data; judge each item separately; do not decide answers from group stereotypes; choose a position on the scale directly | Context-use rule added in the context-added condition |
| Output | JSON with reason, thought, and answers (response option numbers for Dedication 1 to Absorption 4) | Same |

The format of the user message was as follows. The values are hypothetical and shown only to illustrate the format (translated from Korean).

```
# Input Data
- Respondent background information:
- Gender: 2 (female)
- Average monthly household income: 5 (3 million to under 4 million KRW)
- Household size: 4 persons
...
- Student's own responses:
- Self-esteem 1 (I am satisfied with myself): 3 (somewhat true)
- Daily study time 7 (time spent studying on my own on weekdays): 4 (1 hour to under 2 hours)
...
```

The context-use rule in the context-added condition read: "The Korean educational context is a background shared by all respondents. When this respondent's actual responses are given, prioritize them over the context, and do not shift answers in one direction on the basis of the context alone." It was placed before the last response rule.

# Appendix B: Prompt Composition by Experiment in Example 1

The system prompt used the same template in all experiments (role, variable descriptions, input format, response rules, output format), and the variable descriptions included only the variables actually sent to the LLM in that experiment.

**Table B1**

*Content of the System and User Prompts by Experiment in Example 1*

| Experiment | Added to the variable descriptions | Data in the user prompt |
| --- | --- | --- |
| 1 | Response scale, target item | None (question only) |
| 2 | + Respondent basic information (gender, grade) | Basic information |
| 3 | + Items of the same subscale (Dedication 1, 2, 4) and subscale description | Basic information, responses to the same subscale |
| 4 | + 12 items of the other subscales and subscale descriptions | Basic information, responses to the same subscale, responses to the other subscales |
| 5 | Experiment 3 configuration + Korean educational context (Appendix C) and context-use rule | Same as Experiment 3 |
| 6 | Experiment 3 configuration with the target item changed to Efficacy 1 and the subscale to efficacy | Basic information, responses to Efficacy 2, 3, 4 |

# Appendix C: Summary of the Korean Educational Context

The context text used in Experiment 5 of Example 1 and in the context-added condition of Example 2 consisted of three parts: an overview of the survey, competitive college admissions and educational zeal, and the free-semester and free-year systems. It covered the college enrollment rate of 2018 high school graduates (69.7%) and the reasons adolescents want a college education (Statistics Korea & Ministry of Gender Equality and Family, 2019); the participation rate in private tutoring among middle school students (69.6%), the hours spent, and the main reasons (Statistics Korea & Ministry of Education, 2019); and the background and course of the free-semester system, including that about half of all middle schools nationwide operated the free-year system in 2018 and that its implementation varied by region and school (Ministry of Education, 2017). The full text is included in the system prompts in the online materials.

# Appendix D: Group Differences by Gender and Urbanicity

Table D1 compares differences in academic engagement scores by gender and urbanicity in the observed data, the background condition, and the twin condition.

**Table D1**

*Differences in Academic Engagement Scores by Gender and Urbanicity (Cohen's d)*

| Subscale | Observed: F − M | Observed: city − town | Background: F − M | Background: city − town | Twin: F − M | Twin: city − town |
| --- | --- | --- | --- | --- | --- | --- |
| Dedication | .01 | .04 | .14 | .13 | −.10 | .19 |
| Vigor | −.20 | .00 | .13 | −.02 | −.19 | .14 |
| Efficacy | −.29 | .16 | .07 | .12 | −.23 | .16 |
| Absorption | −.09 | .04 | .18 | −.02 | −.07 | .15 |
| Total | −.18 | .07 | .16 | .06 | −.17 | .18 |

*Note.* Standardized mean differences in subscale mean scores. F − M = female minus male; city − town = large city minus town/township. Group sizes: male 1,405, female 1,185, large city 1,087, town/township 367 (the 1,136 students in small and medium cities were excluded from the urbanicity comparison). The background condition is Experiment 7, and the twin condition is Experiment 8.